\documentclass[sigconf]{acmart}
\AtBeginDocument{%
  }

\copyrightyear{2026}
\acmYear{2026}
\setcopyright{cc}
\setcctype{by-nc-nd}
\acmConference[AMI '26]{The 1st International Workshop on Agentic Multimodal Intelligence: Models, Benchmarks, and Applications}{November 10--14, 2026}{Rio de Janeiro, Brazil}
\acmBooktitle{The 1st International Workshop on Agentic Multimodal Intelligence: Models, Benchmarks, and Applications (AMI '26), November 10--14, 2026, Rio de Janeiro, Brazil}
\acmDOI{10.1145/3841452.3841490}
\acmISBN{979-8-4007-2941-6/2026/11}

\usepackage{pifont}

\newcommand{\cmark}{\ding{51}}
\newcommand{\xmark}{\ding{55}}

\begin{document}

\title{MM-SkillBench \& MM-SkillRouter: Benchmarking and Routing Multimodal Skills for Agents}
\titlenote{This work was performed at HiDream.ai.}
\author{Siqi Wan}
\affiliation{%
  \institution{University of Science and Technology of China}
  \city{Hefei}
  \country{China}
}
\email{wansiqi4789@mail.ustc.edu.cn}
\orcid{0009-0003-7958-3041}

\author{Jingwen Chen}
\affiliation{%
  \institution{HiDream.ai Inc.}
  \city{Beijing}
  \country{China}
}
\email{chenjingwen@hidream.ai}
\orcid{0000-0002-7917-6003}

\author{Yehao Li}
\affiliation{%
  \institution{HiDream.ai Inc.}
  \city{Beijing}
  \country{China}
}
\email{liyehao@hidream.ai}
\orcid{0000-0002-9603-1113}

\author{Yingwei Pan}
\affiliation{%
  \institution{HiDream.ai Inc.}
  \city{Beijing}
  \country{China}
}
\email{pandy@hidream.ai}
\orcid{0000-0002-4344-8898}

\author{Ting Yao}
\affiliation{%
  \institution{HiDream.ai Inc.}
  \city{Beijing}
  \country{China}
}
\email{tiyao@hidream.ai}
\orcid{0000-0001-7587-101X}

\author{Tao Mei}
\affiliation{%
  \institution{HiDream.ai Inc.}
  \city{Beijing}
  \country{China}
}
\email{tmei@hidream.ai}
\orcid{0000-0002-5990-7307}

\renewcommand{\shortauthors}{Siqi Wan et al.}

\begin{abstract}
Agent performance increasingly depends on the ability to understand, select and reuse external skills. 
Recent skill routing methods begin to equip agents with suitable skills by encoding each skill into textual representations, and then retrieving the most relevant skill for a given user request.
However, text-only skills may be insufficient enough to capture the full information required for agent execution.
Particularly, for multimodal tasks, this text-only format weakens retrieval signals and limits the ability of multimodal agents to select skills grounded in visual context. 
Despite recent progress in skill routing, learning to retrieve multimodal skills for agents remains largely unexplored.
To address this gap, we introduce MM-SkillBench, a large-scale multimodal skill benchmark. 
MM-SkillBench contains 34,421 training samples of multimodal skill and 500 evaluation queries across 13 diverse categories. 
To support multimodal skill retrieval, we first equip each skill with visual skill card, textual skill summary and schema, structuring its intent, inputs, outputs, constraints, execution flow, and visual semantics in a retrieval-friendly form.
we then identify skill samples that require multimodal queries, such as requests involving screenshots, visual examples, or image-grounded observations, and synthesize corresponding queries with visual inputs for these samples. 
Building on this benchmark, we propose MM-SkillRouter, the first skill router for multimodal agents. MM-SkillRouter first retrieves candidate skills leveraging multimodal skill representations and then reranks them for fine-grained query-skill matching. 
Experiments show that MM-SkillRouter consistently improves multimodal skill selection, achieving 0.698\% Hit@1 and outperforming baselines by 24.2\%, which indicates that multimodal skill formulation provide additional stronger skill representations and offer a practical path toward more accurate skill routing for multimodal agents. \href{https://github.com/HiDream-ai/MM-SkillRouter}{Project page: https://github.com/HiDream-ai/MM-SkillRouter}.

\end{abstract}




\maketitle

\begin{figure}[t]
  \centering
  \includegraphics[width=1.0\linewidth]{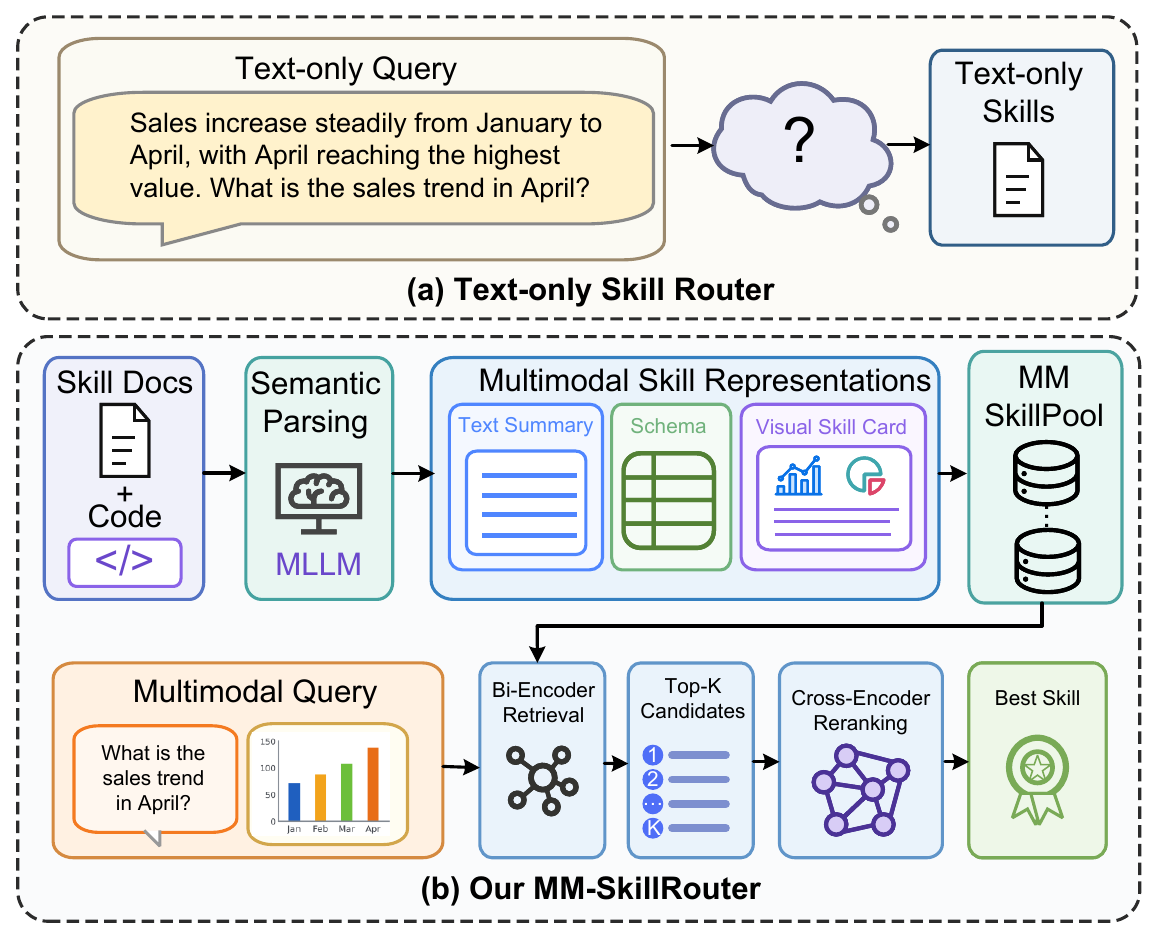}
  \vspace{-0.25in}
  \caption{Previous skill routers retrieve external skills for user queries in purely text-only format, limiting routing accuracy for prectical mutilmodal tasks.
  MM-SkillBench addresses this problem by representing each skill as visual skill card, textual skill summary and schema.
  Built upon this benchmark, MM-SkillRouter learns multimodal query--skill matching through a two-stage retrieval framework, enabling accurate skill routing over a large-scale skill pool.
}
  \label{fig:intro}
  \vspace{-0.2in}
\end{figure}

\section{Introduction}

\begin{table*}[t]
\centering
\small
\setlength{\tabcolsep}{4.5pt}
\renewcommand{\arraystretch}{1.1}

\caption{
\textbf{Summary of Skill Routing Benchmarks.}
We compare benchmarks in terms of multimodal queries,
multimodal skill representations, full-pool retrieval,
and dataset and retrieval scale.
\textit{Full Pool} indicates retrieval over the complete evaluation-specific skill pool,
which may be a held-out subset of the total skill corpus.
}
\label{tab:benchmark_comparison}

\begin{tabular}{lcccccccc}
\toprule
\textbf{Benchmark} &
\textbf{Venue} &
\textbf{MM Query} &
\textbf{MM Skill} &
\textbf{Full Pool} &
\textbf{\#Skills} &
\textbf{Eval Pool} &
\textbf{\#Train} &
\textbf{\#Eval}
\\
\midrule

SkillRouter~\cite{zheng2026skillrouter}
& arXiv'26
& \xmark
& \xmark
& \cmark
& $\sim$80K
& $\sim$80K
& 37,979
& 75
\\

SkillRet~\cite{cho2026skillret}
& arXiv'26
& \xmark
& \xmark
& \cmark
& 17,810
& 6,660
& 63,259
& 4,997
\\

SRA-Bench~\cite{srabench}
& arXiv'26
& \xmark
& \xmark
& \cmark
& 26,262
& 26,262
& --
& 5,400
\\

R3-Skill~\cite{wang2026r3skill}
& arXiv'26
& \xmark
& \xmark
& \cmark
& 10,246
& 2,050
& 30,287
& 5,696
\\

\midrule

\textbf{MM-SkillBench (Ours)}
& --
& \cmark
& \cmark
& \cmark
& \textbf{34,421}
& \textbf{34,421}
& \textbf{34,421}
& \textbf{500}
\\

\bottomrule
\end{tabular}
\end{table*}

As multimodal language agents become more capable, they increasingly rely on reusable skills, which serve as procedural units that specify how a particular class of tasks should be executed. These skills may take the form of prompt modules, tool-use policies, execution workflows, API contracts, or visual reasoning routines~\cite{agent_skill_survey}.
In small skill libraries, users may directly specify the desired skill. This assumption no longer holds when agent systems scale to thousands of skills. In that regime, the agent must first retrieve a small set of relevant skills from a large skill pool before execution. 
Skill routing therefore becomes a core component of scalable agents, as it directly affects context efficiency, execution reliability, and downstream task success~\cite{zheng2026skillrouter,cho2026skillret}.

Recent work~\cite{zheng2026skillrouter,cho2026skillret,wang2026r3skill} begin to study skill routing for agent systems, in which skills are typically encoded into textual representations and candidate skills are then retrieved and reranked for a given user request.
As summarized in Table~\ref{tab:benchmark_comparison}, existing benchmarks have substantially increased the scale of this problem, evaluating full-pool retrieval over skill libraries ranging from 10K to 80K skills and providing up to tens of thousands of training and evaluation instances. However, despite this progress, all existing benchmarks assume text-only queries and skills.
This formulation has shown promise for text-centric settings, but it does not transfer well to multimodal tasks, such as visual document analysis, and image-grounded tool use.

As illustrated in Figure~\ref{fig:intro}, existing skill-routing benchmarks largely overlook the inherent multimodal characteristics of many agent tasks, in which a user query is often accompanied by visual context such as images, screenshots, interface states, or grounded observations~\cite{zhang2022comprehensive}. Meanwhile, the corresponding matched skills also inherently involve multimodal information and cannot be fully represented by text alone. Nevertheless, prior skill routers typically represent each candidate skill using only textual descriptions and match multimodal queries against a pool of text-only skills. This text-only formulation discards important information from the skill side, leading to lossy skill representations and inaccurate query--skill matching~\cite{han2021finegrained,ma2022xclip}.
As a result, text-only skill representations often miss key retrieval signals and make skill selection less reliable for multimodal tasks.

To address this gap, we introduce MM-SkillBench, a large-scale benchmark for multimodal skill routing. 
As shown in Table~\ref{tab:benchmark_comparison}, MM-SkillBench differs from existing skill-routing benchmarks by jointly supporting multimodal queries, multimodal skill representations.
Starting from skill documents and code, we build a unified scalable processing pipeline that structures each skill into retrieval-oriented multimodal representations. 
For each skill, we first construct a visual skill card, textual skill summary and schema that together capture its intent, inputs, outputs, constraints, execution flow, and visual semantics.
We then identify skill samples whose usage naturally requires multimodal queries, such as requests involving screenshots, interface examples, visual observations, or image-grounded instructions, and synthesize multimodal queries for these samples. 
The resulting benchmark contains 34,421 multimodal skill training samples and 500 multimodal evaluation queries, where each query must retrieve its target skill from the complete pool. In evaluation, unlike prior text-only benchmarks, MM-SkillBench supports textual and visual queries, while representing each candidate skill with a text summary, a structured schema, and a visual skill card.
This benchmark provides a controlled setting for studying whether multimodal query/skill representations can improve retrieval for multimodal agents.

Building on this benchmark, we propose MM-SkillRouter, a multimodal retrieve-and-rerank framework for agent skill routing. MM-SkillRouter reformulates both user queries and candidate skills as multimodal representations, enabling direct multimodal query--skill matching.
Given a text, image, or mixed query, the model first performs bi-encoder retrieval over this multimodal index to recall candidate skills, and then applies a cross-encoder reranker for fine-grained query-skill matching. 
Compared with prior text-only skill routers~\cite{zheng2026skillrouter,cho2026skillret,wang2026r3skill}, our framework has two clear advantages. First, it gives the retriever access to visual and structural cues that are missing in plain-text skill descriptions. Second, it enables skill routing to compare multimodal queries with skills in a shared representation that preserves visual structure, execution constraints, and interaction patterns, rather than collapsing these signals into text, thereby improving alignment between query evidence and skill semantics and yielding more reliable routing for visually grounded tasks. Experiments show that multimodal skill routing is a distinct and challenging setting that is not well handled by text-only retrievers. On MM-SkillBench, MM-SkillRouter achieving 0.698\% Hit@1 and outperforming baselines by 24.2\% These results show that multimodal skill cards and structured multimodal skill representations provide stronger retrieval signals and offer a practical path toward more accurate skill routing for multimodal agents.

Our work makes three contributions. First, we formalize multimodal skill routing as a new problem for multimodal language agents, moving beyond text-only skill routing. Second, we introduce MM-SkillBench, a large-scale benchmark with multimodal queries and retrieval-oriented multimodal skill representations. Third, we propose MM-SkillRouter, a multimodal retrieve-and-rerank framework that uses textual summaries, structured schemas, and visual skill cards to improve skill selection accuracy.
\section{Related Works}

\begin{figure*}[t]
  \centering
  \includegraphics[width=1.0\linewidth]{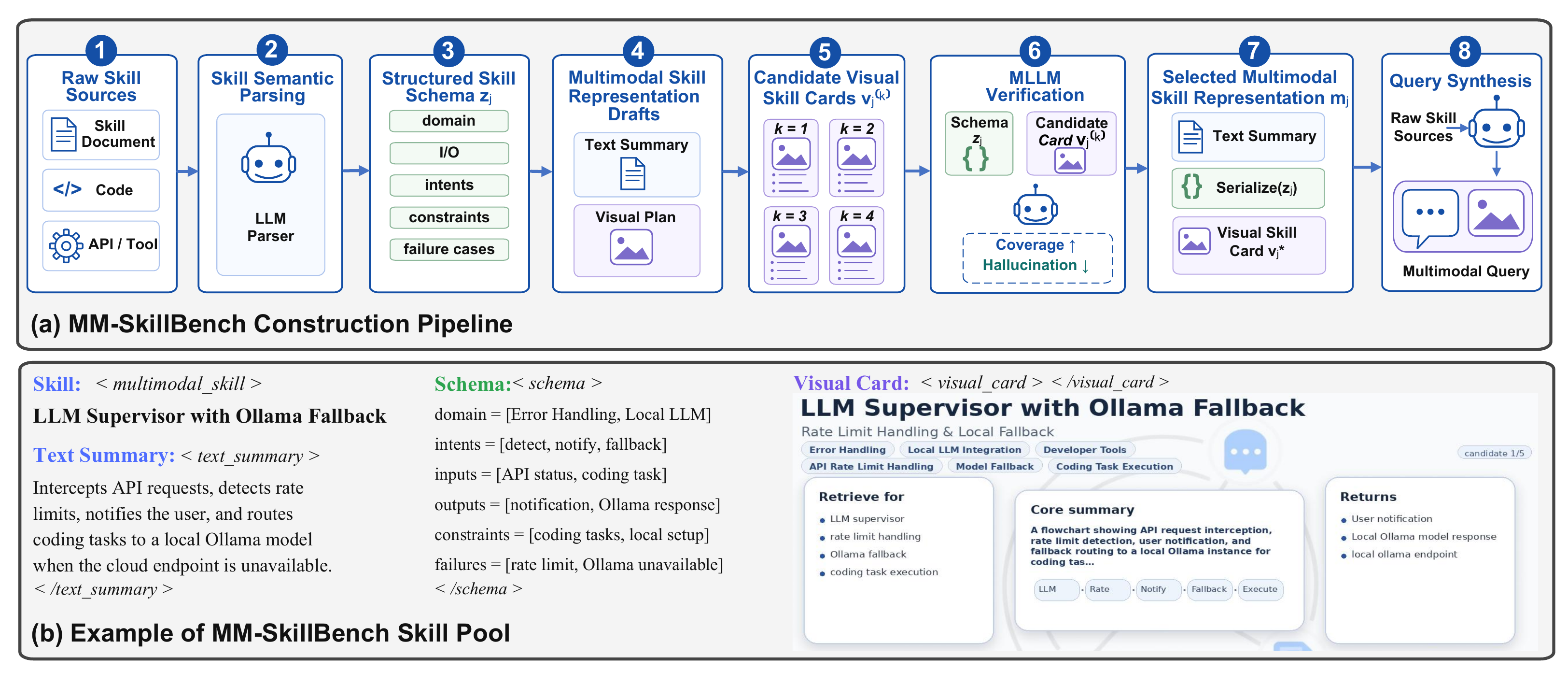}
  \vspace{-0.25in}
  \caption{(a) Existing skill routers represent both user queries and candidate skills only as text, which discards visual information required by multimodal tasks and may result in inaccurate query--skill matching. MM-SkillRouter constructs multimodal skill representations from skill documents and code through semantic parsing, where each skill is represented by a textual summary, a structured schema, and a visual skill card. (b) Illustrates an example skill.}
  \label{fig:benchmark}
  \vspace{-0.2in}
\end{figure*}

\subsection{Tool Retrieval}
Tool-augmented LLMs use external APIs and software to extend model capabilities. Gorilla~\cite{patil2023gorilla} and ToolLLM~\cite{qin2023toolllm} study large-scale API use, while API-Bank~\cite{li2023apibank} and MetaTool~\cite{huang2024metatool} provide tool-use benchmarks. As tool collections grow, selection becomes a retrieval problem: ToolRerank~\cite{zheng2024toolrerank} improves candidate ordering and ToolRet~\cite{shi2025toolret} shows the limitations of general-purpose retrievers. These methods, however, primarily represent tools through textual names, descriptions, and API documentation.

\subsection{Skill Routing}
Agent skills package richer procedural knowledge than individual tools, including instructions, workflows, API contracts, and code. 
SkillRouter~\cite{zheng2026skillrouter} studies large-scale skill routing and proposes a two-stage retrieve-and-rerank framework based on complete skill contents.
SkillRet~\cite{cho2026skillret} introduces a large-scale benchmark for skill retrieval and demonstrates the effectiveness of retrieval-oriented training.
R3-Skill~\cite{wang2026r3skill} further models compatibility among retrieved skills for multi-skill routing.
Existing methods nevertheless assume text-only queries and skills, whereas routing for MLLM agents may depend on visual evidence such as objects, layouts, and spatial relations. Our work extends skill routing to multimodal queries and multimodal skill representations.

\subsection{Multimodal Retrieval}

Recent studies extend tool selection to multimodal agents.
MLLM-Tool~\cite{wang2024mllmtool} trains MLLMs to select tools from visual- or audio-grounded instructions.
RaTA-Tool~\cite{mattioli2026ratatool} further formulates open-world multimodal tool selection as a retrieval problem, matching structured task descriptions generated from multimodal queries against machine-readable tool descriptions.
VLM2Vec-V2~\cite{meng2025vlm2vecv2} learns unified embeddings for text, images, videos, and visual documents, extending multimodal embedding learning beyond natural-image retrieval.
\cite{opensearchai2025opsmmembedding,han2021finegrained,ma2022xclip} similarly maps text, images, image--text pairs, visual documents, and videos into a shared dense embedding space.
\cite{gu2025unimev2,gu2025breaking} uses an MLLM as a semantic judge to identify informative hard negatives and provide soft supervision for both embedding learning and reranking.
LamRA~\cite{liu2025lamra} repurposes generative multimodal language models as retrievers and rerankers through multimodal instruction tuning and pointwise or listwise ranking objectives.
For visual document retrieval, ColPali~\cite{faysse2024colpali} directly encodes rendered document pages into multi-vector representations, while ColNomic-Embed-Multimodal~\cite{nomicai2025colnomic} adopts late interaction to support fine-grained matching between textual queries and visually rich documents.

\section{Method}
\label{sec:method}

Our approach consists of two parts.
We construct MM-SkillBench, as illustrated in Fig.~\ref{fig:benchmark}, a benchmark that converts raw skill documents and code into retrieval-oriented multimodal skill representations and pairs them with multimodal routing queries.
Second, we introduce MM-SkillRouter, a two-stage retrieve-and-rerank framework that first retrieves a small candidate set with a multimodal bi-encoder and then selects the most relevant skill with a multimodal cross-encoder.
Unlike prior skill routers that rely on text-only representations, our framework reformulates both user queries and candidate skills as multimodal representations, enabling direct matching between textual and visual information on both sides.

\subsection{MM-SkillBench Construction}
\label{sec:benchmark}

\noindent \textbf{Task Formulation.}
We study skill routing over a large skill pool
$\mathcal{S}=\{s_j\}_{j=1}^{M}$.
Each raw skill contains heterogeneous sources, including skill documents, implementation code, and API or tool specifications.
Given a user query $q_i$, the goal is to retrieve the target skill $s_i^{+}$ from the full skill pool.
The query can contain text, an image, or both:
\begin{equation}
q_i = (x_i, I_i),
\end{equation}
This formulation supports text, image, and mixed queries within a unified routing task.

A central challenge is how to represent each skill for effective retrieval.
Raw skill documents are often lengthy, heterogeneous, and dominated by implementation-specific details, making it difficult to expose the skill's intent, inputs, outputs, constraints, and execution logic in a compact and discriminative form.
We therefore convert every raw skill into a retrieval-oriented multimodal representation,
\begin{equation}
m_j = \left(t_j, z_j, v_j\right),
\end{equation}
where $t_j$ is a concise text summary, $z_j$ is a structured skill schema, and $v_j$ is a visual skill card.
The resulting representation preserves complementary semantic signals for multimodal retrieval.

\noindent \textbf{Skill Semantic Parsing.}
We first parse the raw skill sources into a unified semantic representation.
Given the skill document $d_j$ and associated code or tool specification $c_j$, an LLM-based semantic parser produces
\begin{equation}
z_j = \mathcal{P}(d_j, c_j),
\end{equation}
where $z_j$ is a structured skill schema.

The schema describes the information that determines when a skill should be selected, including its domain, main intents, inputs and outputs, execution constraints, failure cases, and representative trigger queries.
The resulting schema abstracts away implementation details and retains the capability-level signals most relevant to routing, such as intent, inputs and outputs, constraints, and failure conditions, allowing skills with similar surface descriptions to be distinguished by their actual functionality. 
In parallel, we generate a concise textual summary $t_j$ from the same semantic representation.
Compared with the original skill document, which often mixes routing-relevant capabilities with code-level descriptions, usage examples, and implementation details, $t_j$ retains the routing-relevant skill attributes needed to identify the skill, yielding a compact and focused representation for query--skill matching.

\noindent \textbf{Retrieval-Oriented Visual Planning.}
Directly generating an illustration image from a long skill document often yields visuals that are weakly aligned with the source content and fail to highlight the key capabilities needed to identify the skill.
We therefore introduce an intermediate visual planning stage.
Given the structured schema $z_j$, an MLLM planner generates a visual specification
\begin{equation}
p_j = \mathcal{G}_{\mathrm{plan}}(z_j).
\end{equation}

The visual plan first selects the routing-relevant concepts to be conveyed, including key entities, relations, execution steps, inputs, outputs, and constraints. 
It then specifies how these elements should be organized to clearly present the skill's core capabilities, execution structure, and input--output relations. 
By retaining only the most informative content and arranging it in a compact layout, the plan provides a focused visual specification for card generation rather than directly rendering the full skill document.
This intermediate planning stage serves two purposes. 
First, by deriving the visual specification from the structured skill schema, it keeps the generated content consistent with the capabilities and constraints of the source skill. 
Second, it prioritizes routing-relevant information that helps distinguish target skill from functionally similar alternatives.

\noindent \textbf{Candidate Skill Card Generation.}
Recent image generative foundation models have demonstrated strong capabilities in high-quality visual content synthesis~\cite{hidreami1technicalreport,hidreamolimage,qwen-image,wan2025vtonvllm}.
Based on the visual plan, an image generator produces a set of candidate visual skill cards,
\begin{equation}
\mathcal{V}_j =
\left\{
v_j^{(1)}, \ldots, v_j^{(K)}
\right\}.
\end{equation}
Each candidate instantiates the planned content and layout into a compact visual card, presenting the selected skill information through structured visual components rather than directly reproducing the source document.
The generated cards provide a visual representation complementary to the textual summary and structured schema.
Generating multiple candidates also introduces variation in visual organization, allowing the subsequent verification stage to select the card that best represents the skill.

\noindent \textbf{MLLM Verification and Filtering.}
Generated visual cards may omit important concepts or introduce unsupported capabilities.
We therefore use an MLLM verifier to compare every candidate against its source schema. 
Let $\mathcal{C}_j=\{c_{jn}\}_{n=1}^{N_j}$ denote the set of
routing-relevant concepts derived from the skill schema.
For each candidate card $v_j^{(k)}$, the MLLM verifier examines whether
each concept $c_{jn}$ is visually represented, producing a binary
verification result $a_{jn}^{(k)} \in \{0,1\}$.
We compute the semantic coverage of the candidate as:
\begin{equation}
\mathrm{Cov}\left(v_j^{(k)}\right)
=
\frac{1}{N_j}
\sum_{n=1}^{N_j}
a_{jn}^{(k)},
\end{equation}
To further assess the faithfulness of each candidate, the verifier
examines the semantic content presented in the card and checks whether
it is supported by the source skill.
Let,
\begin{equation}
\mathcal{E}_j^{(k)}
=
\left\{
e_{jm}^{(k)}
\right\}_{m=1}^{M_j^{(k)}}
\end{equation}
denote the set of semantic units identified from candidate
$v_j^{(k)}$.
For each unit $e_{jm}^{(k)}$, the verifier produces:
\begin{equation}
h_{jm}^{(k)}
=
\begin{cases}
1, & \text{if } e_{jm}^{(k)} \text{ is unsupported by } z_j, \\
0, & \text{otherwise},
\end{cases}
\end{equation}
where $z_j$ is the source skill schema.
We define the hallucination rate as:
\begin{equation}
\mathrm{Hall}\left(v_j^{(k)}\right)
=
\frac{1}{M_j^{(k)}}
\sum_{m=1}^{M_j^{(k)}}
h_{jm}^{(k)}.
\end{equation}

We select the final visual card by jointly considering semantic
coverage and hallucination:
\begin{equation}
v_j^{*}
=
\arg\max_{v_j^{(k)} \in \mathcal{V}_j}
\left[
\mathrm{Cov}\left(v_j^{(k)}\right)
-
\lambda
\mathrm{Hall}\left(v_j^{(k)}\right)
\right],
\end{equation}
where $\lambda$ controls the penalty for unsupported visual content.
Finally, the selected card is combined with the textual summary and
serialized schema to form the multimodal skill representation:
\begin{equation}
m_j
=
\left(
t_j,
\mathrm{Serialize}(z_j),
v_j^{*}
\right).
\end{equation}
We refer to this triplet as a multimodal skill representation.
The visual card complements, rather than replaces, the textual and structured descriptions.

\noindent \textbf{Multimodal Query Construction.}
For each target skill, we use a strong LLM to generate diverse task queries that reflect its functionality, forming query--skill pairs for training. 
We represent all queries in a unified multimodal format, where textual queries describe the task in natural language and image queries provide the visual evidence needed to identify the target capability.
All three query types share the same routing target, allowing the benchmark to directly evaluate whether a skill router can generalize beyond text-only inputs.
Regardless of the input modality, each query is associated with a target skill, enabling unified evaluation of skill routing across mutilmodal queries.

\begin{figure}[t]
  \centering
  \includegraphics[width=1.0\linewidth]{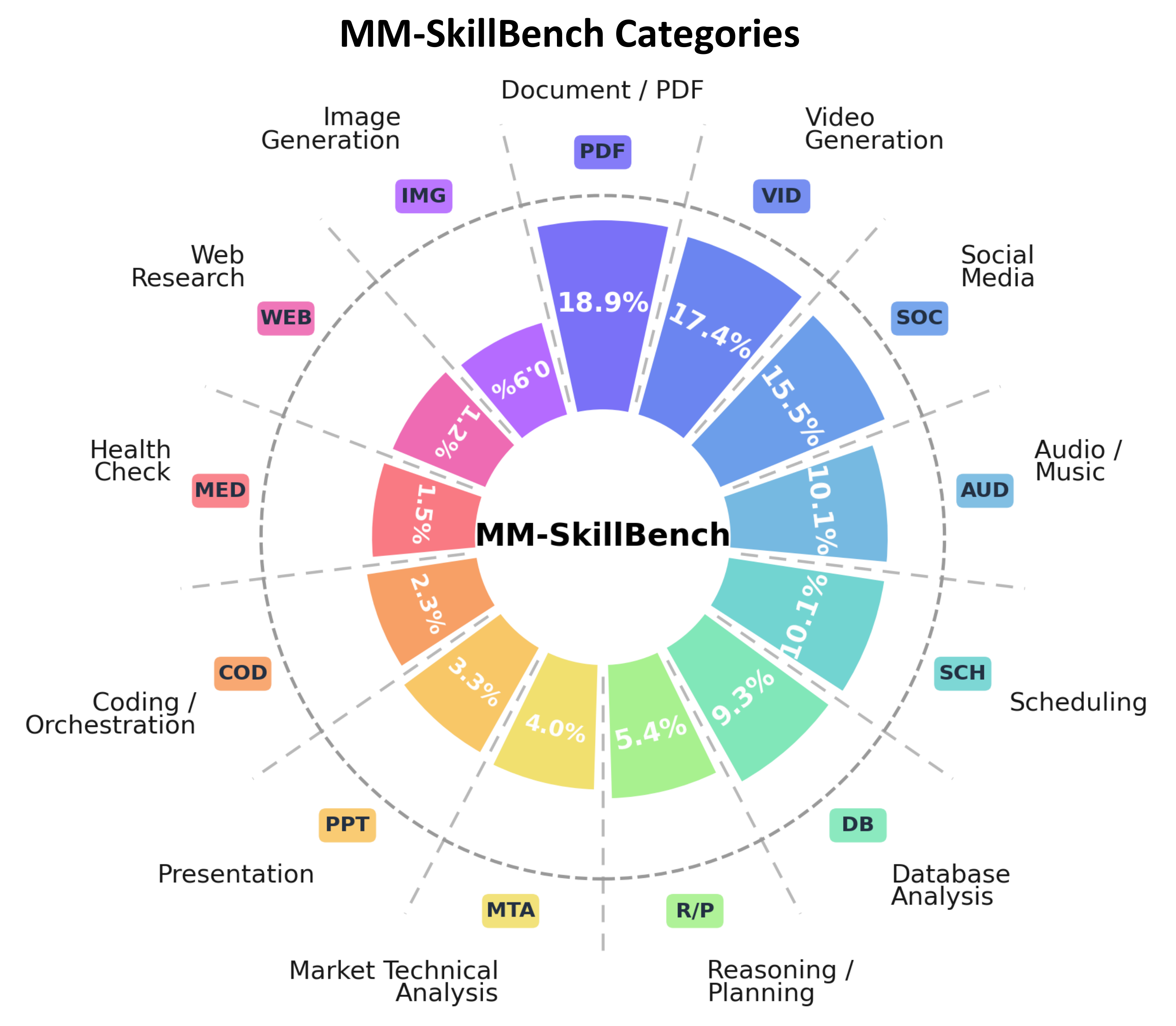}
  \vspace{-0.25in}
  \caption{Distribution of skills across the 13 categories in MM-SkillBench. The benchmark covers diverse skill domains and retains a large scale skill pool, requiring models to distinguish the target skill from both cross-category candidates and functionally similar skills within the same category.}
  \label{fig:categories}
  \vspace{-0.2in}
\end{figure}

\noindent \textbf{Dataset Statistics.} Finally, the obtained MM-SkillBench contains 34,421 training instances and 500 held-out evaluation queries across 13 skill categories, as shown in Fig.~\ref{fig:categories}.

\begin{figure}[t]
  \centering
  \includegraphics[width=0.95\linewidth]{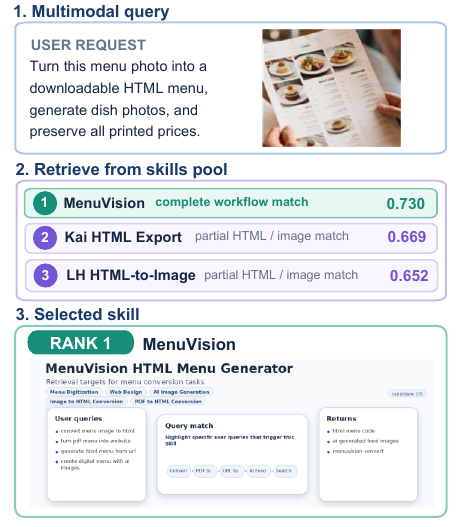}
  \vspace{-0.1in}
  \caption{An example of multimodal skill routing.}
  \label{fig:agent}
  \vspace{-0.3in}
\end{figure}

\subsection{MM-SkillRouter}
\label{sec:skillrouter}

Given MM-SkillBench, we train a two-stage multimodal skill router.
The first stage uses a bi-encoder to efficiently retrieve a small candidate set from the full skill pool.
The second stage uses a cross-encoder to jointly compare the query with each candidate and produce the final ranking.
We denote the two models as MMSR-Emb and MMSR-Rank, respectively. We show an example in Fig.~\ref{fig:agent}.

\subsubsection{Multimodal Bi-Encoder Retrieval}

\noindent \textbf{Multimodal Encoding.}
The retriever independently encodes a query and a skill representation into a shared embedding space.
For query $q_i$ and skill $m_j$, we compute
\begin{equation}
\mathbf{e}_i^{q}
=
f_{\theta}(q_i),
\qquad
\mathbf{e}_j^{s}
=
f_{\theta}(m_j),
\end{equation}
where $f_{\theta}$ is a multimodal encoder.

The query input can contain text, an image, or both.
The skill input jointly contains the text summary, serialized schema, and visual skill card.
We normalize both embeddings and measure their relevance using cosine similarity:
\begin{equation}
r_{\mathrm{ret}}(q_i,m_j)
=
\frac{
(\mathbf{e}_i^{q})^{\top}\mathbf{e}_j^{s}
}{
\|\mathbf{e}_i^{q}\|_2
\|\mathbf{e}_j^{s}\|_2
}.
\end{equation}
This design allows multimodal queries and multimodal skill representations to be indexed in the same semantic space.
In our implementation, the retriever is instantiated from a Qwen3-VL embedding model.

\noindent \textbf{Hard Negative Mining.}
Random negative skills are often too easy because large skill pools contain many unrelated domains.
To train a more discriminative retriever, we assign ten hard negatives to each training query.
We construct the negative set:
\begin{equation}
\mathcal{N}_i
=
\mathcal{N}_i^{\mathrm{sem}}
\cup
\mathcal{N}_i^{\mathrm{lex}}
\cup
\mathcal{N}_i^{\mathrm{cat}},
\end{equation}
where
$\mathcal{N}_i^{\mathrm{sem}}$ contains semantically similar skills,
$\mathcal{N}_i^{\mathrm{lex}}$ contains skills with strong surface-level lexical overlap, and
$\mathcal{N}_i^{\mathrm{cat}}$ contains skills from the same category.
These negatives are intentionally close to the positive skill.
Such examples encourage the model to learn fine-grained capability boundaries rather than broad domain similarity.

\noindent \textbf{In-Batch Contrastive Learning.}
For each query $q_i$, let $m_i^{+}$ denote its positive skill.
The candidate set used for training includes the positive skill, its explicit hard negatives, and skills from other examples in the same batch:
\begin{equation}
\mathcal{C}_i
=
\{m_i^{+}\}
\cup
\mathcal{N}_i
\cup
\mathcal{B}_i,
\end{equation}
where $\mathcal{B}_i$ denotes in-batch negatives.
We optimize the retriever using the InfoNCE objective:
\begin{equation}
\mathcal{L}_{\mathrm{ret}}
=
-
\frac{1}{B}
\sum_{i=1}^{B}
\log
\frac{
\exp
\left(
r_{\mathrm{ret}}(q_i,m_i^{+})/\tau
\right)
}{
\sum_{m \in \mathcal{C}_i}
\exp
\left(
r_{\mathrm{ret}}(q_i,m)/\tau
\right)
},
\end{equation}
where $B$ is the batch size and $\tau$ is a temperature parameter.
The objective pulls multimodal queries closer to their target skill representations while separating them from confusable skills.
We train the retriever for one epoch and use the resulting model, MMSR-Emb, to construct the candidate lists for reranker training.

\subsubsection{Multimodal Cross-Encoder Reranking}

The bi-encoder provides efficient full-pool retrieval but encodes the query and skill independently.
This limits its ability to model fine-grained interactions among query content, textual skill semantics, structured fields, and visual skill information.
We therefore introduce a second-stage multimodal cross-encoder.
For every training query, MMSR-Emb retrieves the top-20 candidate skills:
\begin{equation}
\mathcal{R}_i
=
\left\{
m_{i1},\ldots,m_{i20}
\right\}.
\end{equation}
Each list contains candidate skills together with their relevance labels.
The reranker jointly processes the query and one candidate skill:
\begin{equation}
r_{ij}
=
g_{\phi}
\left(
q_i,
t_{ij},
z_{ij},
v_{ij}
\right),
\end{equation}
where $g_{\phi}$ is a multimodal cross-encoder.
Unlike the retriever, the reranker can directly compare visual evidence in the query with the visual skill card while also using textual and structured skill information.
Given the relevance logits of all 20 candidates, we normalize them jointly:
\begin{equation}
p_{ij}
=
\frac{
\exp(r_{ij})
}{
\sum_{k=1}^{20}
\exp(r_{ik})
}.
\end{equation}
We then optimize a listwise cross-entropy objective:
\begin{equation}
\mathcal{L}_{\mathrm{rank}}
=
-
\frac{1}{B}
\sum_{i=1}^{B}
\log p_{i y_i},
\end{equation}
where $y_i$ is the index of the positive skill in the candidate list.

Different from pairwise binary classification, the listwise objective directly models competition among all retrieved skills.
This is important for skill routing because many candidates can share the same domain, entities, or surface terms while differing in their actual capabilities.
The resulting model is denoted as MMSR-Rank.

\subsubsection{Inference}

At inference time, we pre-compute the embeddings of all multimodal skill representations and store them in the skill index.
Given a new multimodal query, MMSR-Emb first computes its query embedding and retrieves the top-20 candidates using cosine similarity.
MMSR-Rank then jointly evaluates the query with each candidate and returns the top-ranked skill.
Formally,
\begin{equation}
\widehat{s}
=
\arg\max_{m_j \in \mathrm{TopK}_{\mathrm{ret}}(q)}
g_{\phi}(q,m_j).
\end{equation}
The two-stage design combines the scalability of embedding-based retrieval with the fine-grained multimodal matching ability of cross-encoder reranking.
Both stages operate on the same retrieval-oriented skill representation, which consists of a text summary, a structured schema, and a visual skill card. This unified representation distinguishes MM-SkillRouter from prior text-only skill routing methods.

\section{Experiments}
\label{sec:experiments}

\subsection{Experimental Setup}

\noindent \textbf{Benchmark and Evaluation Protocol.}
We evaluate all methods on MM-SkillBench.
Each evaluation query is associated with one target skill, and all methods retrieve from the same complete skill pool.
Following the formulation in Sec.~\ref{sec:benchmark}, a query may contain text, an image, or both, while a skill may be represented using its textual summary, structured schema, visual skill card, or their combination.
Unless otherwise specified, we adopt the full multimodal setting:
\begin{equation}
q_i=(x_i,I_i),
\qquad
m_j=
\left(
t_j,
\mathrm{Serialize}(z_j),
v_j^{*}
\right),
\end{equation}
where $x_i$ and $I_i$ denote the textual and visual components of query $q_i$, either of which may be absent.
The skill representation $m_j$ consists of the textual summary $t_j$, the serialized structured schema $\mathrm{Serialize}(z_j)$, and the selected visual skill card $v_j^{*}$.

\noindent \textbf{Evaluation Metrics.}
We evaluate our skill routing using Hit@1, MRR@10, and Recall@K for
$K\in\{10,20,50\}$.
Hit@1 measures the proportion of evaluation queries for which the correct target skill is successfully ranked in the first position.
MRR@10 measures the reciprocal rank of the target skill when it appears within the top 10 retrieved results, thereby reflecting its overall ranking position.
Recall@K measures the proportion of evaluation queries for which the target skill is successfully included among the top $K$ retrieved candidate skills.
Higher values consistently indicate better retrieval and ranking performance for all reported evaluation metrics.

\noindent \textbf{Baselines.}
We compare MM-SkillRouter with general-purpose multimodal embedding models, including VLM2Vec-V2~\cite{meng2025vlm2vecv2}, Ops-MM-Embedding~\cite{opensearchai2025opsmmembedding}, UniME-V2~\cite{gu2025unimev2}, ColNomic-Embed-Multimodal~\cite{nomicai2025colnomic}.
We also compare against widely used text embedding models and existing skill-routing methods, including Qwen3-Embedding~\cite{zhang2025qwen3embedding} and SkillRouter~\cite{zheng2026skillrouter}.
All methods are evaluated on MM-SkillBench under a unified retrieval protocol, using the same routing targets and the complete candidate skill pool.
Multimodal methods are evaluated using the original benchmark inputs, which preserve both textual and visual information.
For text-only methods, we construct a corresponding image-free evaluation setting by removing visual inputs from both the query and skill representations, while retaining exactly the same evaluation queries, target skills, candidate skills, and full-pool retrieval setting.

\noindent \textbf{Implementation Details.}
We initialize MMSR-Emb from a pretrained Qwen3-VL embedding model.
For each query, we construct ten hard negatives using semantically similar skills, skills with overlapping lexical content, and skills from the same category.
The retriever is trained for one epoch with an in-batch InfoNCE objective.
To train MMSR-Rank, the trained retriever first retrieves the top-20 candidates for each training query.
The cross-encoder then jointly scores the query and each candidate and is optimized using listwise cross-entropy over the retrieved candidate set.
During inference, all skill embeddings are precomputed.
MMSR-Emb retrieves an initial candidate set from the complete skill pool, after which MMSR-Rank produces the final ordering of the top-20 candidates.

\begin{table}[t]
\centering
\small
\resizebox{0.49\textwidth}{!}{
\begin{tabular}{@{}llccccc@{}}
\toprule
\textbf{Model} & 
\textbf{Params} &
\textbf{Hit@1} & 
\textbf{MRR@10} &
\textbf{R@10} &
\textbf{R@20} &
\textbf{R@50} \\
\midrule
VLM2Vec-V2 \cite{meng2025vlm2vecv2} & 2B & 0.270 & 0.339 & 0.514 & 0.604 & 0.726 \\
Ops-MM-Emb \cite{opensearchai2025opsmmembedding}& 8B & 0.392 & 0.485 & 0.692 & 0.772 & 0.848 \\
UniME-V2 \cite{gu2025unimev2}& --  & 0.286 & 0.362 & 0.554 & 0.618 & 0.736 \\

ColNomic-Embed \cite{nomicai2025colnomic}& -- & 0.250 & 0.349 & 0.554 & 0.611 & 0.704\\
\textbf{MMSR-Emb} & 2B & \textbf{0.588} & \textbf{0.668} & \textbf{0.833} & \textbf{0.907} & \textbf{0.952} \\

\bottomrule
\end{tabular}
}
\caption{
Main multimodal retrieval results on MM-SkillBench.
The default setting uses multimodal queries and multimodal skill representations.
Higher is better for all metrics.
}
\label{tab:encoder_results_main}
\vspace{-0.1in}
\end{table}

\begin{table}[t]
\centering
\small
\resizebox{0.49\textwidth}{!}{
\begin{tabular}{@{}llccccc@{}}
\toprule
\textbf{Model} &
\textbf{Hit@1} &
\textbf{MRR@10} &
\textbf{R@10} &
\textbf{R@20} &
\textbf{R@50} \\
\midrule
Qwen3-Emb-0.6B \cite{zhang2025qwen3embedding}& 0.502 & 0.586 & 0.770 & 0.826 & 0.874 \\
Qwen3-Emb-8B \cite{zhang2025qwen3embedding} & 0.508 & 0.597 & 0.786 & 0.838 & 0.890 \\
SR-Emb-0.6B \cite{zheng2026skillrouter} & 0.542 & 0.623 & 0.796 & 0.848 & 0.890 \\

\midrule
Qwen3VL-Emb-2B \cite{li2026qwen3vlembedding} (Text-only)
 & 0.418 & 0.504 & 0.682 & 0.744 & 0.828 \\
\textbf{MMSR-Emb-2B (Text-only)}
& \textbf{0.563}
& \textbf{0.645}
& \textbf{0.818}
& \textbf{0.854}
& \textbf{0.951} \\
\bottomrule
\end{tabular}
}
\caption{Embedding retrieval performance on the text-only version of MM-SkillBench. Visual inputs/contexts are removed from both queries and skills.}
\label{tab:text_only_emb}
\vspace{-0.1in}
\end{table}

\begin{table}[t]
\centering
\small
\setlength{\tabcolsep}{2.5pt}
\resizebox{0.45\textwidth}{!}{
\begin{tabular}{@{}llccccc@{}}
\toprule
\textbf{Query} &
\textbf{Model} &
\textbf{H@1} & 
\textbf{MRR} &
\textbf{R@10} &
\textbf{R@20} &
\textbf{R@50} \\
\midrule
Text-only
& Base Emb
& 0.418 & 0.505 & 0.703 & 0.757 & 0.824 \\
Text-only
& MMSR-Emb & 0.550 & 0.649 & 0.802 & 0.887 &0.937\\

Multimodal & MMSR-Emb & \textbf{0.588} & \textbf{0.668}
& \textbf{0.833} & \textbf{0.907} & \textbf{0.952} \\

\bottomrule
\end{tabular}
}
\caption{
Effect of query modality on skill retrieval.
Text-only queries contain natural-language instructions, while multimodal queries contain visual evidence.
}
\label{tab:query_modality}
\vspace{-0.2in}
\end{table}

\begin{table*}[t]
\centering
\small
\begin{tabular}{@{}llcccc@{}}
\toprule
\textbf{Retriever + Reranker} &
\textbf{Hit@1} &
\textbf{MRR@10} &
\textbf{R@10} &
\textbf{R@20} &
\textbf{R@50} \\
\midrule
UniME-V2-Emb-2B + UniME-V2-Rank-2B \cite{gu2025unimev2} & 
0.425 & 0.502 & 0.662 & 0.680 &0.750 \\

LamRA-Emb-8B + LamRA-Rank-8B \cite{liu2025lamra} &
0.488 & 0.564 & 0.683 &0.686 & 0.842 \\

Qwen3-VL-Emb-2B + Qwen3-VL-Rank-2B \cite{li2026qwen3vlembedding} &
0.535 & 0.621 & 0.732 &0.787 &0.830 \\

\textbf{MMSR-Emb-2B + MMSR-Rank-2B} & \textbf{0.698} & \textbf{0.777} & \textbf{0.842} & \textbf{0.890} & \textbf{0.942} \\
\bottomrule
\end{tabular}
\caption{Retrieval + Reranking results on the multimodal version of MM-SkillBench.}
\label{tab:mm_rerank}
\vspace{-0.2in}
\end{table*}

\begin{table*}[t]
\centering
\small
\begin{tabular}{@{}llcccc@{}}
\toprule
\textbf{Retriever + Reranker} &
\textbf{Hit@1} &
\textbf{MRR@10} &
\textbf{R@10} &
\textbf{R@20} &
\textbf{R@50} \\
\midrule
Qwen3-Emb-0.6B + Qwen3-Rank-0.6B \cite{zhang2025qwen3embedding}
& 0.478 & 0.565 & 0.752& 0.804& 0.874 \\

Qwen3-Emb-8B + Qwen3-Rank-8B \cite{zhang2025qwen3embedding}
& 0.523 & 0.605 & 0.801& 0.855& 0.906 \\

SR-Emb-0.6B + SR-Rank-0.6B \cite{zheng2026skillrouter}
& 0.464 & 0.574 & 0.814 & 0.866 & 0.890 \\

Qwen3-VL-Emb-2B + Qwen3-VL-Rank-2B \cite{li2026qwen3vlembedding} (Text-only)
& 0.326 & 0.457 & 0.688 & 0.724 &0.828 \\

\textbf{MMSR-Emb-2B + MMSR-Rank-2B (Text-only)}
& \textbf{0.584} & \textbf{0.657} & \textbf{0.816} & \textbf{0.870} & \textbf{0.928} \\
\bottomrule
\end{tabular}
\caption{Retrieval + Reranking results on the text-only version of MM-SkillBench.}
\label{tab:text_only_rerank}
\vspace{-0.2in}
\end{table*}

\begin{table*}[t]
\centering
\small
\begin{tabular}{@{}lccccc@{}}
\toprule
\textbf{Skill Representation} &
\textbf{Hit@1} & 
\textbf{MRR@10} &
\textbf{R@10} &
\textbf{R@20} &
\textbf{R@50} \\
\midrule

Raw Skill Sources
& 0.548 & 0.634 & 0.810 & 0.873 & 0.936 \\

Text Summary ($t_j$)
&0.562 & 0.640 & 0.815 & 0.888 & 0.942 \\

Text Summary $t_j$ + Schema $z_j$
& 0.563 & 0.645 & 0.818 & 0.854 & 0.951 \\

Text Summary $t_j$ + Schema $z_j$ + Visual Card $v_j$
& \textbf{0.588} & \textbf{0.668} & \textbf{0.833} & \textbf{0.907} & \textbf{0.952} \\

\bottomrule
\end{tabular}
\caption{
Effect of Text Summary $t_j$, Schema $z_j$, and Visual Card $v_j$ on skill retrieval.
}

\label{tab:skill_representation}
\vspace{-0.2in}
\end{table*}

\subsection{Main Results}

\noindent \textbf{Multimodal Skill Retrieval.}
Table~\ref{tab:encoder_results_main} reports the retrieval results under the default MM-SkillBench setting, where both queries and skill representations contain multimodal information.
MMSR-Emb achieves the best performance across all five metrics, reaching 0.588 Hit@1, 0.668 MRR@10, 0.833 R@10, 0.907 R@20, and 0.952 R@50.
Compared with Ops-MM-Emb, the strongest general-purpose baseline in this setting, MMSR-Emb improves Hit@1 and MRR@10 by 19.6 and 18.3 percentage points, respectively.
The gains remain consistent at larger retrieval cutoffs, with improvements of 14.1 points in R@10, 13.5 points in R@20, and 10.4 points in R@50.
Notably, MMSR-Emb uses only 2B parameters but substantially outperforms the 8B Ops-MM-Emb model, indicating that the improvement does not result from a larger model size.
Instead, the results suggest that training on multimodal query--skill pairs produces representations that are more suitable for skill-level relevance estimation than general-purpose multimodal embedding objectives.
The particularly large gains in Hit@1 and MRR@10 show that MMSR-Emb not only retrieves the target skill within a broader candidate set, but also places it closer to the top of the ranking.

\noindent \textbf{Text-only Skill Retrieval.}
Table~\ref{tab:text_only_emb} evaluates retrieval after removing visual information from both queries and skills, allowing us to examine whether the improvement of MMSR-Emb depends entirely on multimodal inputs.
Under this setting, MMSR-Emb-2B improves its pretrained Qwen3VL-Emb-2B backbone from 0.418 to 0.563 in Hit@1 and from 0.504 to 0.645 in MRR@10, corresponding to gains of 14.5 and 14.1 percentage points.
It also raises R@10, R@20, and R@50 by 13.6, 11.0, and 12.3 points, respectively.
These improvements show that routing-oriented training substantially changes embedding space even when only textual inputs are available.
MMSR-Emb-2B also outperforms existing text embedding and skill-routing baselines.
Compared with SR-Emb-0.6B, the strongest text-only baseline in Hit@1, MMSR-Emb improves Hit@1 and MRR@10 by 2.1 and 2.2 points.
It further improves R@10, R@20, and R@50 by 2.2, 0.6, and 6.1 points, respectively.
MMSR-Emb also surpasses the larger Qwen3-Emb-8B model across all reported metrics, despite using substantially fewer parameters.
These results suggest that the gains of MMSR are not solely produced by visual skill cards.
Rather, the query--skill supervision in MM-SkillBench also provides useful training signals for distinguishing semantically similar skills from textual descriptions alone.

\noindent \textbf{Multimodal Skill Reranking.}
Table~\ref{tab:mm_rerank} compares complete two-stage systems in which an embedding model first retrieves candidate skills and a reranker then refines their ordering.
Among the baselines, Qwen3-VL-Emb-2B combined with Qwen3-VL-Rank-2B achieves the highest Hit@1, MRR@10, R@10, and R@20, while the LamRA combination obtains the highest baseline R@50.
In comparison, MMSR-Emb-2B combined with MMSR-Rank-2B achieves 0.698 Hit@1 and 0.777 MRR@10, outperforming the strongest corresponding baseline results by 16.3 and 15.6 percentage points.
This margin is larger than the difference among the general-purpose reranking systems, showing that the MMSR pipeline provides a clear improvement in top-ranked skill selection.
The MMSR combination also achieves 0.842 R@10, 0.890 R@20, and 0.942 R@50.
Relative to the strongest baseline for each recall metric, these results correspond to improvements of 11.0 points in R@10, 10.3 points in R@20, and 10.0 points in R@50.
The consistent gains across both ranking accuracy and candidate recall indicate that MMSR-Rank does not improve Hit@1 merely by promoting a small subset of candidates.
Instead, the complete pipeline maintains stronger coverage across multiple retrieval depths while assigning higher ranks to the target skills.
This result suggests that jointly comparing a query with the textual summary, structured schema, and visual skill card provides more useful relevance signals than reranking general-purpose multimodal representations.

\noindent \textbf{Text-only Skill Reranking.}
Table~\ref{tab:text_only_rerank} evaluates two-stage systems on the text-only version of MM-SkillBench.
MMSR-Emb-2B combined with MMSR-Rank-2B achieves the strongest overall performance, reaching 0.584 Hit@1, 0.657 MRR@10, 0.816 R@10, 0.870 R@20, and 0.928 R@50.
Compared with the strongest competing result for each metric, the MMSR pipeline improves Hit@1 by 6.1 percentage points, MRR@10 by 5.2 points, R@10 by 0.2 points, R@20 by 0.4 points, and R@50 by 2.2 points.
The larger improvements in Hit@1 and MRR@10 than in recall indicate that the primary benefit of MMSR-Rank in the text-only setting is more accurate ordering among already retrieved candidates.
Compared with the text-only MMSR-Emb retriever in Table~\ref{tab:text_only_emb}, adding MMSR-Rank increases Hit@1 from 0.563 to 0.584 and MRR@10 from 0.645 to 0.657.
However, the changes in recall are not uniformly positive: R@20 increases from 0.854 to 0.870, while R@10 decreases slightly from 0.818 to 0.816 and R@50 decreases from 0.951 to 0.928.
This behavior indicates that reranking mainly concentrates relevant skills near the top of the ranking rather than uniformly improving recall at every cutoff.
In contrast, several general-purpose rerankers substantially reduce Hit@1 relative to their corresponding embedding retrievers.
For example, Qwen3-VL-Emb-2B obtains .418 Hit@1 before reranking, whereas its text-only retriever--reranker combination obtains only 0.326.
Similarly, the SR combination decreases Hit@1 from 0.542 to 0.464.
These results show that a general-purpose reranker may disrupt an already useful retrieval order when its relevance objective is not aligned with skill routing, whereas MMSR-Rank consistently improves the most important top-ranking metrics.

\subsection{Ablation Study}

\noindent \textbf{Effect of Query Modality.}
Table~\ref{tab:query_modality} evaluates MMSR-Emb under text-only and multimodal query settings.
For text-only queries, MMSR-Emb substantially outperforms the base encoder across all metrics, improving Hit@1 from 0.418 to 0.550 and MRR@10 from 0.505 to 0.649.
Recall also increases from 0.703, 0.757, and 0.824 to 0.802, 0.887, and 0.937 at cutoffs 10, 20, and 50, respectively.
When visual evidence is included in the query, MMSR-Emb achieves further improvements, reaching 0.588 Hit@1 and 0.668 MRR@10.
Compared with its text-only query results, the multimodal setting improves Hit@1 by 3.8 percentage points and yields consistent gains across all recall cutoffs.
These results show that MMSR-Emb remains effective when only textual queries are available, while visual query information provides additional gains in retrieval performance.

\noindent \textbf{Effect of Skill Representation.}
Table~\ref{tab:skill_representation} examines how different skill representations affect retrieval performance.
Replacing the raw skill sources with the text summary consistently improves all metrics, increasing Hit@1 from 0.548 to 0.562 and MRR@10 from 0.634 to 0.640.
Adding the structured schema yields further gains in Hit@1, MRR@10, R@10, and R@50, although its effect on R@20 is not consistent.
When the visual skill card is further incorporated, the complete representation $(t_j,z_j,v_j)$ achieves the best performance across all five metrics, reaching 0.588 Hit@1, 0.668 MRR@10, and 0.907 R@20.
Compared with the text-and-schema representation, the visual card improves Hit@1 and MRR@10 by 2.5 and 2.3 percentage points, respectively, while also increasing recall at all reported cutoffs.
Overall, the complete multimodal representation improves Hit@1 and MRR@10 by 4.0 and 3.4 percentage points over the raw skill sources.
These results show that summarizing and structuring the original skill content provides a stronger textual representation for retrieval, while the visual skill card contributes additional information that further improves both top-ranked prediction and candidate recall.

\section{Conclusion}

We presented MM-SkillBench and MM-SkillRouter to study multimodal skill routing for multimodal agents.
Unlike existing skill-routing benchmarks and methods that represent queries and skills only with text, MM-SkillBench introduces multimodal queries together with retrieval-oriented multimodal skill representations consisting of textual summaries, structured schemas, and visual skill cards.
Building on this benchmark, MM-SkillRouter performs multimodal retrieve-and-rerank over these representations, and enables more accurate matching between user requests and candidate skills.
Experiments on MM-SkillBench demonstrate that multimodal query/skill representations consistently improve accuracy over both general-purpose multimodal retrieval models and existing text-only skill routing methods.
We hope MM-SkillBench will provide a standardized benchmark for future research on multimodal skill routing and scalable agent system development.

\begin{acks}
This work was supported by the Key Science \& Technology Project of Anhui Province No. 202523o09050002 and Beijing Nova Program No. 20240484681.
\end{acks}

\bibliographystyle{ACM-Reference-Format}
\bibliography{ref}

\end{document}